\documentclass[10pt,letterpaper]{article}
\pdftrailerid{}
\usepackage[hmargin=0.89in,vmargin=0.78in]{geometry}
\usepackage{amsmath,amssymb,booktabs,graphicx}
\usepackage[expansion=false]{microtype}
\usepackage[hidelinks]{hyperref}
\hypersetup{pdftitle={When Patch Grids Agree on the Wrong Point},pdfauthor={Chengzhu Zhang, Zixin Jia, Qianyi Zhou, LongZan Luo, Huixuan Liang}}
\newcommand{\MatchedScheduleRows}{%
\multicolumn{6}{@{}l}{\textbf{ResNet-50}} \\
Cosine & Levels & $24.44 \to 31.05$ & $19.19 \to 17.47$ & $5.25 \to 13.57$ & $76.88 \to 75.20$ \\
 & $\Delta$ [95\% CI] & $+6.61\;[2.86, 11.12]$ & $-1.71\;[-3.51, -0.01]$ & $+8.32\;[3.38, 14.07]$ & $-1.68\;[-4.05, 0.47]$ \\
Site axis & Levels & $28.75 \to 31.05$ & $24.17 \to 19.99$ & $4.59 \to 11.06$ & $71.95 \to 71.97$ \\
 & $\Delta$ [95\% CI] & $+2.30\;[0.78, 3.96]$ & $-4.18\;[-7.88, -0.96]$ & $+6.47\;[2.10, 11.66]$ & $+0.02\;[-1.60, 1.83]$ \\
Archived & Levels & $28.76 \to 31.05$ & $24.17 \to 19.98$ & $4.59 \to 11.07$ & $71.94 \to 72.14$ \\
 & $\Delta$ [95\% CI] & $+2.29\;[0.77, 3.96]$ & $-4.18\;[-7.88, -0.97]$ & $+6.47\;[2.10, 11.68]$ & $+0.20\;[-1.48, 2.04]$ \\
\addlinespace
\multicolumn{6}{@{}l}{\textbf{DINOv2-S/14}} \\
Cosine & Levels & $6.04 \to 7.17$ & $4.84 \to 5.07$ & $1.20 \to 2.10$ & $68.85 \to 73.54$ \\
 & $\Delta$ [95\% CI] & $+1.13\;[-1.06, 2.84]$ & $+0.22\;[-0.81, 0.99]$ & $+0.90\;[-0.30, 2.01]$ & $+4.69\;[2.74, 6.58]$ \\
Site axis & Levels & $6.53 \to 7.74$ & $5.58 \to 5.48$ & $0.95 \to 2.26$ & $68.81 \to 73.23$ \\
 & $\Delta$ [95\% CI] & $+1.21\;[0.47, 1.90]$ & $-0.10\;[-0.35, 0.18]$ & $+1.31\;[0.48, 2.12]$ & $+4.43\;[1.78, 7.82]$ \\
Archived & Levels & $6.53 \to 7.73$ & $5.58 \to 5.47$ & $0.95 \to 2.26$ & $68.81 \to 73.23$ \\
 & $\Delta$ [95\% CI] & $+1.19\;[0.46, 1.88]$ & $-0.11\;[-0.37, 0.17]$ & $+1.30\;[0.48, 2.12]$ & $+4.42\;[1.76, 7.81]$ \\
\addlinespace
}
\newcommand{\ScheduleRows}{%
DeiT-Ti/16 & 7.47 & 6.37 & 1.10 & 73.40 & 8.80 & 5.77 & 3.04 & 78.54 & +1.94 [1.05, 3.01] \\
DINOv2-S/14 & 6.53 & 5.58 & 0.95 & 68.81 & 7.73 & 5.47 & 2.26 & 73.23 & +1.30 [0.48, 2.12] \\
FiT3D-S/14 & 14.39 & 13.17 & 1.22 & 79.78 & 15.61 & 12.32 & 3.29 & 82.77 & +2.07 [1.05, 3.03] \\
ResNet-50 & 28.76 & 24.17 & 4.59 & 71.94 & 31.05 & 19.98 & 11.07 & 72.14 & +6.47 [2.10, 11.68] \\
}
\newcommand{\ScheduleSensitivityRows}{%
DeiT-Ti/16 & 3 & +1.94 [1.05, 3.01] & +1.93 & [1.51, 2.15] & +1.33 & -0.60 \\
DeiT-Ti/16 & 5 & +1.74 [0.99, 2.57] & +1.82 & [1.43, 1.91] & +1.19 & -0.55 \\
DeiT-Ti/16 & 10 & +0.36 [-0.64, 1.08] & +1.09 & [0.20, 0.78] & +0.24 & -0.12 \\
\addlinespace
DINOv2-S/14 & 3 & +1.30 [0.48, 2.12] & +2.29 & [1.08, 1.57] & +1.19 & -0.11 \\
DINOv2-S/14 & 5 & +1.15 [0.36, 1.98] & +2.11 & [0.91, 1.36] & +1.11 & -0.04 \\
DINOv2-S/14 & 10 & +0.65 [0.24, 1.12] & +1.10 & [0.49, 0.75] & +0.93 & +0.28 \\
\addlinespace
FiT3D-S/14 & 3 & +2.07 [1.05, 3.03] & +3.04 & [1.81, 2.39] & +1.22 & -0.85 \\
FiT3D-S/14 & 5 & +1.90 [0.96, 2.76] & +2.79 & [1.69, 2.20] & +1.34 & -0.56 \\
FiT3D-S/14 & 10 & +1.11 [0.35, 1.81] & +1.58 & [0.90, 1.35] & +1.10 & -0.00 \\
\addlinespace
ResNet-50 & 3 & +6.47 [2.10, 11.68] & +11.44 & [4.82, 7.32] & +2.29 & -4.18 \\
ResNet-50 & 5 & +5.91 [1.74, 11.15] & +10.30 & [4.20, 6.61] & +2.13 & -3.78 \\
ResNet-50 & 10 & +3.58 [1.04, 6.68] & +5.51 & [2.44, 3.97] & +1.62 & -1.97 \\
\addlinespace
}
\newcommand{\PairingRows}{%
DeiT-Ti/16 & Site axis & 6.11 & 8.83 & +2.72 [1.02, 5.15] \\
DINOv2-S/14 & Site axis & 5.86 & 7.68 & +1.82 [0.94, 2.86] \\
FiT3D-S/14 & Site axis & 12.48 & 14.89 & +2.41 [1.41, 3.52] \\
ResNet-50 & Site axis & 14.93 & 34.55 & +19.62 [13.57, 25.65] \\
\midrule
DINOv2-B/14 & Site axis & 6.26 & 8.83 & +2.57 [1.55, 3.70] \\
DINOv2-B/14 & Cosine & 5.05 & 7.18 & +2.13 [1.11, 3.30] \\
ConvNeXtV2-B & Site axis & 17.88 & 46.01 & +28.14 [22.70, 33.57] \\
ConvNeXtV2-B & Cosine & 10.99 & 21.92 & +10.93 [7.01, 15.00] \\
}
\newcommand{\OffsetRows}{%
DINOv2-B/14 & Cosine & Same wrong & 3.70 & 7.84 & 8.00 & 9.17 & 7.18 & 5.61 \\
DINOv2-B/14 & Cosine & Either wrong & 68.90 & 76.39 & 76.26 & 79.09 & 75.16 & 70.84 \\
DINOv2-B/14 & Site axis & Same wrong & 5.14 & 11.57 & 9.05 & 9.57 & 8.83 & 6.06 \\
DINOv2-B/14 & Site axis & Either wrong & 69.21 & 76.76 & 76.85 & 75.95 & 74.69 & 70.75 \\
\addlinespace
ConvNeXtV2-B & Cosine & Same wrong & 6.80 & 25.90 & 25.20 & 29.79 & 21.92 & 16.17 \\
ConvNeXtV2-B & Cosine & Either wrong & 74.35 & 94.25 & 93.58 & 96.90 & 89.77 & 90.87 \\
ConvNeXtV2-B & Site axis & Same wrong & 42.89 & 46.22 & 45.53 & 49.41 & 46.01 & 43.02 \\
ConvNeXtV2-B & Site axis & Either wrong & 86.66 & 88.48 & 88.89 & 92.02 & 89.01 & 88.00 \\
\addlinespace
}
\newcommand{\BlurRows}{%
DINOv2-B/14 & Same wrong (\%) & 3.23 & 21.56 & 4.24 \\
DINOv2-B/14 & Precision (\%) & 54.10 & 7.52 & 54.79 \\
DINOv2-B/14 & Pose success & 25/32 & 2/32 & 28/32 \\
\addlinespace
ConvNeXtV2-B & Same wrong (\%) & 4.46 & 27.56 & 11.89 \\
ConvNeXtV2-B & Precision (\%) & 52.59 & 1.17 & 26.86 \\
ConvNeXtV2-B & Pose success & 22/32 & 0/32 & 16/32 \\
\addlinespace
}
\newcommand{\RetrievalSensitivityRows}{%
DINOv2-B/14 & cosine & 3 & +1.91 [0.67, 3.35] & -1.56 [-3.20, -0.03] & +1.94 [-0.64, 4.47] & -4.32 [-6.68, -2.17] \\
DINOv2-B/14 & cosine & 5 & +1.50 [0.44, 2.90] & -1.59 [-3.12, -0.25] & +1.30 [-1.09, 3.86] & -5.06 [-7.20, -3.10] \\
DINOv2-B/14 & cosine & 10 & +0.78 [-0.04, 1.90] & -0.98 [-1.82, -0.25] & -0.65 [-2.52, 0.96] & -5.57 [-7.77, -3.49] \\
DINOv2-B/14 & site & 3 & +0.92 [-0.69, 2.43] & -2.77 [-4.52, -1.13] & +1.54 [-1.21, 4.54] & -3.94 [-5.86, -1.91] \\
DINOv2-B/14 & site & 5 & +0.98 [-0.72, 2.64] & -2.56 [-4.28, -0.91] & +1.69 [-0.89, 4.59] & -3.91 [-5.76, -2.07] \\
DINOv2-B/14 & site & 10 & +0.34 [-1.12, 1.73] & -1.66 [-2.98, -0.61] & -0.37 [-2.09, 1.52] & -4.28 [-6.00, -2.68] \\
\addlinespace
ConvNeXtV2-B & cosine & 3 & +9.38 [6.49, 12.29] & -5.75 [-9.32, -2.22] & +16.52 [9.12, 24.43] & +1.10 [-0.17, 2.32] \\
ConvNeXtV2-B & cosine & 5 & +8.74 [5.78, 11.80] & -5.27 [-9.03, -1.73] & +15.99 [8.69, 23.87] & +0.53 [-0.79, 1.87] \\
ConvNeXtV2-B & cosine & 10 & +5.19 [3.39, 7.03] & -2.96 [-4.67, -1.34] & +13.54 [7.49, 20.04] & -0.53 [-2.14, 1.49] \\
ConvNeXtV2-B & site & 3 & +0.13 [-0.99, 1.24] & -2.99 [-4.39, -1.77] & +1.35 [-0.04, 3.06] & -1.01 [-2.69, 0.44] \\
ConvNeXtV2-B & site & 5 & +0.30 [-0.80, 1.33] & -3.06 [-4.41, -1.96] & +1.47 [-0.01, 3.17] & -1.29 [-3.00, 0.22] \\
ConvNeXtV2-B & site & 10 & +0.90 [-0.04, 1.89] & -2.45 [-3.54, -1.42] & +3.91 [1.65, 6.78] & -1.40 [-2.59, -0.05] \\
\addlinespace
}
\newcommand{\FixedBudgetRecordingRows}{%
fr1\_floor & 5 & 5 & 26.1 & 5/8 & 26.4 & 5/9 & 23.9 & 3/7 & 10.3 & 0/6 \\
fr1\_plant & 6 & --- & 43.0 & 10/12 & 46.2 & 12/12 & 32.0 & 7/12 & 21.2 & 6/12 \\
fr1\_teddy & 5 & 2 & 63.2 & 3/6 & 69.1 & 5/6 & 46.0 & 3/4 & 22.7 & 1/3 \\
fr2\_pioneer\_360 & 4 & 1, 2 & 33.1 & 2/5 & 41.8 & 4/5 & 51.9 & 3/4 & 24.9 & 2/4 \\
fr2\_pioneer\_slam & 1 & 0, 2, 3, 4, 5 & 52.6 & 0/2 & 50.0 & 0/2 & 15.4 & 0/0 & 7.7 & 0/0 \\
fr3\_sitting\_static & 6 & --- & 81.1 & 12/12 & 79.7 & 12/12 & 85.4 & 12/12 & 39.2 & 10/12 \\
fr3\_sitting\_xyz & 6 & --- & 72.1 & 12/12 & 71.1 & 12/12 & 72.8 & 11/12 & 33.7 & 8/12 \\
fr3\_structure\_texture\_near & 6 & --- & 65.1 & 12/12 & 64.6 & 12/12 & 68.8 & 12/12 & 29.4 & 5/12 \\
fr3\_walking\_rpy & 6 & --- & 60.8 & 10/10 & 61.2 & 9/10 & 52.2 & 8/10 & 30.6 & 5/9 \\
fr3\_walking\_static & 6 & --- & 79.6 & 11/12 & 69.5 & 12/12 & 76.2 & 10/12 & 30.9 & 5/12 \\
fr3\_walking\_xyz & 6 & --- & 70.8 & 12/12 & 71.2 & 12/12 & 75.9 & 10/12 & 35.6 & 5/11 \\
}
\newcommand{\SequentialRecordingRows}{%
fr1\_floor & 38 & 19:28 / 24:31 / 18:32 & 13:29 / 11:30 / 13:32 & 9:28 / 8:26 / 5:30 & 21:36 / 24:35 / 19:35 & 12:25 / 6:24 / 5:24 \\
fr1\_teddy & 31 & 19:26 / 19:26 / 22:27 & 20:29 / 21:28 / 19:28 & 13:21 / 11:22 / 14:22 & 24:29 / 21:27 / 15:27 & 16:23 / 11:22 / 8:22 \\
fr2\_pioneer\_360 & 11 & 4:5 / 5:6 / 2:7 & 3:7 / 3:6 / 3:6 & 3:7 / 3:7 / 3:7 & 6:8 / 5:8 / 6:9 & 2:5 / 3:3 / 2:5 \\
fr3\_sitting\_static & 55 & 55:55 / 55:55 / 55:55 & 55:55 / 55:55 / 55:55 & 55:55 / 55:55 / 55:55 & 55:55 / 52:55 / 43:55 & 55:55 / 54:55 / 34:55 \\
fr3\_walking\_static & 58 & 58:58 / 57:58 / 58:58 & 58:58 / 58:58 / 57:58 & 55:58 / 57:58 / 56:58 & 58:58 / 54:58 / 48:58 & 57:58 / 50:58 / 35:58 \\
fr3\_walking\_xyz & 60 & 53:59 / 54:59 / 56:59 & 57:58 / 57:59 / 57:60 & 50:58 / 53:58 / 55:58 & 58:59 / 52:59 / 41:59 & 52:57 / 43:57 / 27:55 \\
}
\newcommand{\PairedConfigurationContrast}{\ensuremath{+7.42\pp} [3.27, 12.27]}

\newcommand{\F}{\mathbb{F}_2^2}
\newcommand{\cov}{\operatorname{Cov}}
\newcommand{\ind}{\mathbf{1}}
\newcommand{\pp}{\,\mathrm{pp}}
\newcommand{\arm}[1]{\textsc{#1}}
\title{When Patch Grids Agree on the Wrong Point}
\author{%
Chengzhu Zhang\textsuperscript{1}\thanks{Chengzhu Zhang and Zixin Jia contributed equally and share first authorship.}
\quad Zixin Jia\textsuperscript{2}\footnotemark[1]
\quad Qianyi Zhou\textsuperscript{3}
\quad LongZan Luo\textsuperscript{2}
\quad Huixuan Liang\textsuperscript{4}\\[0.45em]
\small \textsuperscript{1}Central University of Finance and Economics
\quad \textsuperscript{2}Peking University\\
\small \textsuperscript{3}University of California, Berkeley
\quad \textsuperscript{4}Tongji University}
\date{}
\begin{document}
\maketitle

\begin{abstract}
Two queries of a posed indoor RGB-D map can retrieve the same wrong
3D point because they share a draw of the descriptor gallery. We measure
excess wrong agreement by comparing shared-draw risk with the risk under
independent pairing of gallery indices, preserving each query's winner
frequencies within a finite bank. On 57 packets from 11 TUM recordings,
we reconstruct high- and low-coherence support schedules with identical
per-view offset frequencies and score both banks by standard cosine.
At 3 cm the high-minus-low excess is $+8.32$ percentage points
(pp) [3.38, 14.07] for ResNet-50 and $+0.90$ pp [$-0.30$, 2.01]
for DINOv2-S/14 (marginal 95\% recording-bootstrap intervals).
The ResNet-50 interval clears the 1 pp practical margin while its
either-query error change remains unresolved. For DINOv2-S/14 the excess
interval spans zero and 1 pp, while either-query error increases by
$+4.69$ pp [2.74, 6.58]. In a separate cosine replay on two other
checkpoints, a raw-mean gallery lowers same-wrong-point risk against
uniform-offset risk and raises it against fixed zero offset. For
ConvNeXtV2-B, either-query error also rises by 16.52 pp against zero
offset and oracle-projected pose success falls from 79 to 47 of 114
attempts. Shared agreement and geometric quality can move in different
directions under the same gallery intervention.
\end{abstract}

\section{Introduction}

A posed RGB-D map can store one descriptor per world point by averaging
features from several support images. Two subsequent queries can retrieve
the same candidate because both see evidence for the point, or because
their retrieval decisions respond similarly to a shared gallery. We ask
how much the latter changes agreement on geometrically wrong candidates.
We keep the two lists of winners intact and compare their wrong agreement
when paired by gallery index and when paired over every ordered pair of
gallery indices. This makes the reference measurable even when the same
wrong candidate is plausible for both queries.

We vary dependence at two levels. Within one gallery bank,
re-pairing changes which draw the two queries share. Across banks,
the controlled experiment changes how offsets co-occur across the five
support views. A search based on support projections provides a high-
and low-coherence assignment with identical per-view offset counts,
point geometry, fusion weights, and query sampling. The two schedules
can yield different winner frequencies. We then use a post-study
scoring audit to test how conclusions about agreement and geometric
accuracy change with the retrieval rule and gallery baseline.

\paragraph{Relation to prior work.}
Ercan evaluates structured four-phase marginalization for dense
prediction and local matching, inverse-aligning outputs before
aggregation~\cite{ercan2026}. We apply the averaging principle to
fixed-weight 3D map-point fusion. The new comparison asks how sharing a
finite-gallery draw changes agreement on \emph{wrong 3D correspondences}
beyond the queries' marginal winner frequencies, and how that
agreement relates to absolute retrieval and conditional pose.
Posed-view feature
fusion also appears in distilled 3D feature fields and open-vocabulary
mapping~\cite{nff3dv,openscene2023}. Our measurements concern explicit rank-one
retrieval from a discrete map. Jiang et al.\ show that geometrically
correct matches from general-purpose features can rank below first in
cosine similarity~\cite{jiang2026}. We measure when the rank-one errors
at two views share a wrong 3D identity. The double-fault measure in
classifier ensembles counts a pair of errors whenever both predictions
are wrong~\cite{kuncheva2003}. Our event additionally requires both
queries to retrieve the same out-of-tolerance 3D ID. We measure its
excess above a sitewise reference formed from all ordered pairs of
gallery indices, preserving each query's winner frequencies within
the bank. Translation sensitivity in
strided convolutional networks motivates including dense convolutional
features~\cite{zhang2019}.

\section{Gallery draws and wrong agreement}
\label{sec:diagnostic}

\paragraph{Map descriptors.}
Let $f_{v,s}(X)$ be the sampled feature in support view $v$ at world site $X$
for offset index $s\in\F$. The pixel offset is $h s$ with $h=\lfloor p/2\rfloor$
for encoder stride $p$. With one relative assignment $b_v\in\F$ per view
and a single global uniform draw $r\in\F$, the fused gallery descriptor is
\begin{equation}
  g_r^b(X)=\sum_v w_v(X) f_{v,b_v\oplus r}(X), \qquad \sum_v w_v(X)=1 .
  \label{eq:fusion}
\end{equation}
The weights are fixed within a packet. At 320 by 240 pixels, write
$d_v=\|u_v-u_{\mathrm{ref}}\|/262.5$ for a parallax proxy from projected
coordinates and $z_v$ for depth. The unnormalized weights are
$(1+d_v^2)^{-2}\,\mathrm{clip}(z_{\mathrm{ref}}/z_v,0,2)^2$.

The \emph{common family} fixes $b_v=0$ for every support. Each of its
four fixed-offset galleries uses one shared offset $r$, with $r=0$
giving the zero-offset gallery. Delivered coherence still depends on the
projected locations $u_v$. The \emph{uniform-offset risk} averages the
risks of the four separate galleries. The \emph{mean gallery}
(\arm{PhaseAvg}) averages the four raw $g_r^b$ vectors before
normalization and evaluates risk by retrieval from that single gallery.

\begin{figure}[!htbp]
 \centering
 \includegraphics[width=\linewidth]{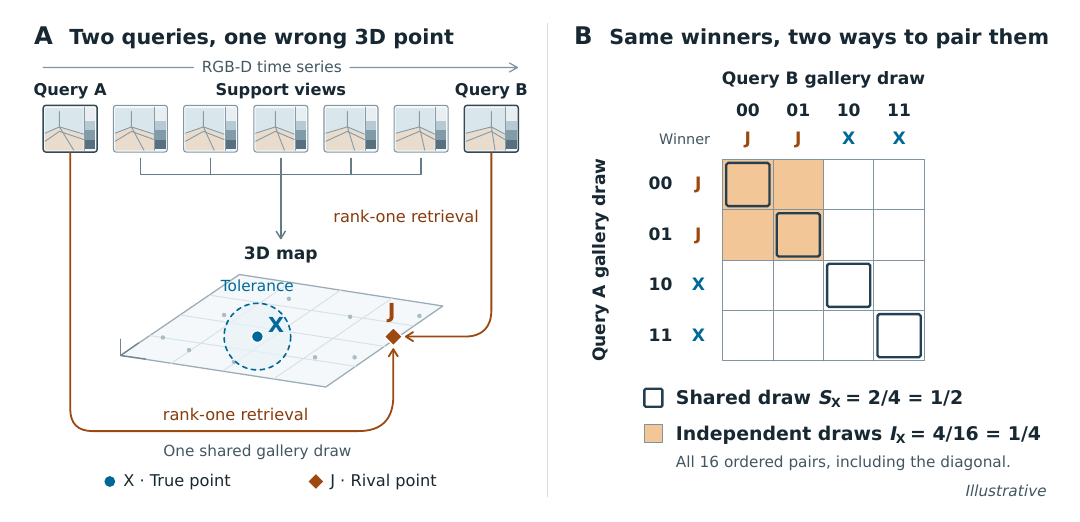}
 \caption{Illustrative wrong agreement at a single site. Both queries retrieve
 the same out-of-tolerance point $J$ on two of four gallery draws.
 Shared pairing uses the four diagonal cells. Independent pairing uses
 all 16 ordered pairs and preserves each query's winner frequencies.}
 \label{fig:pairing}
\end{figure}

\paragraph{Pairing estimand.}
At one query site with truth $X$, let $A_r$ and $B_r$ denote the two
rank-one winners. Let $W_X=\{j:\|X_j-X\|>\tau\}$ be the IDs outside a
geometric tolerance. For $j\in W_X$, set
$a_j(r)=\ind\{A_r=j\}$ and $b_j(r)=\ind\{B_r=j\}$. For a uniform bank
of $R$ realizations,
\begin{align}
 S_X &= \frac{1}{R}\sum_r\sum_{j\in W_X} a_j(r)b_j(r), &
 I_X &= \frac{1}{R^2}\sum_{r,t}\sum_{j\in W_X} a_j(r)b_j(t), \label{eq:si}\\
 S_X-I_X &= \sum_{j\in W_X}\cov_r\!\left[a_j(r),b_j(r)\right].
 \label{eq:cov}
\end{align}
The cross term uses every ordered pair, including the diagonal. Each
query retains its own winner frequencies at each site within that
bank. Factoring the double sum gives the product of those frequencies
and yields the covariance identity. Switching support schedules can
change both queries' marginals, so both $S$ and $I$ can move when we
compare schedules. For example, if both endpoints choose
the same wrong site on exactly two of four draws and are otherwise correct,
$S_X=1/2$ and $I_X=1/4$ (Figure~\ref{fig:pairing}). A wrong rival chosen on every draw contributes
zero to the difference. A negative difference is possible. The reference
describes independent \emph{gallery indices}, conditional on the observed
images and geometry.

We call the same-ID, out-of-tolerance event persistent wrong agreement.
Its shared-draw risk is $S$ for a bank. We also measure the probability
that \emph{either} query is wrong, including cases with different winners.
For a single deterministic gallery $S=I$ holds identically. Either error
rate can change when the gallery changes.

\paragraph{Balanced schedules.}
For every fixed $b_v$, $b_v\oplus r$ visits each offset once. Every
support therefore contributes all four offsets with equal weight for
any relative assignment. Let $\chi_k(s)=(-1)^{k\cdot s}$ and
$H_{v,k}(X)=\tfrac14\sum_s \chi_k(s) f_{v,s}(X)$.
Expand \eqref{eq:fusion} in this Walsh basis and use
$\chi_k(b_v\oplus r)=\chi_k(b_v)\chi_k(r)$.
Then $\bar g(X)=\sum_v w_v H_{v,0}$ is independent of the relative
assignment, and orthogonality gives the raw descriptor variance trace
\begin{equation}
 \frac14\sum_{r\in\F}\|g_r^b(X)-\bar g(X)\|^2
 =\sum_{k\ne0}\left\|\sum_v w_v\,\chi_k(b_v)H_{v,k}(X)\right\|^2 .
 \label{eq:walsh}
\end{equation}
Relative schedules change the alignment of the three nonconstant
components. Cosine normalization removes radial perturbations to first
order, and rank-one retrieval changes at score crossings, so the trace
alone cannot order retrieval errors or pose outcomes.

\paragraph{Schedule selection.}
Delivered coherence is the mean of
$\cos(2\pi[(u_{v,a}-h b_{v,a})-(u_{w,a}-h b_{w,a})]/p)$ over
support pairs $(v,w)$, axes $a$, and the sites passing the support depth
check. With $h=p/2$, flipping one axis in every view changes pairwise
offset differences only by multiples of $p$, so global XOR shifts
preserve coherence. \arm{MaxC} and \arm{MinC} maximize and minimize it
over all $4^5$ assignments using support projections. Each is evaluated
with four global draws. This intervention controls the per-view offset
distribution while varying joint support offsets under the implemented
sampler. For the sequential pose comparison, \arm{MinSched} minimizes
the mean of \eqref{eq:walsh} over map sites.

\section{Benchmark and scoring}
\label{sec:benchmark}

\paragraph{Packets and eligibility.}
A packet contains seven synchronized RGB-D frames spaced by three steps of
the synchronized stream. The inner five frames build the map and the outer
two provide queries. TUM RGB-D documents OpenNI registration of PNG depth
to the color camera, 5000 depth units per meter, and prior undistortion
of the Freiburg 3 images~\cite{tum2012,tumformat}. We match depth and
mocap separately to RGB within 20 ms and resize to $320\times240$ with
area interpolation for RGB and nearest-neighbor for depth. We use
$(f_x,f_y,c_x,c_y)=(262.5,262.5,159.75,119.75)$, half the documented
nominal ROS parameters at $640\times480$, with no additional
undistortion or per-sensor calibration. The system checks depth
consistency under this geometry.

Map construction back-projects an 8-pixel lattice at the central support.
It retains sites with valid predicted and measured depth in all supports and
depth agreement within $\max(3\,\mathrm{cm},0.02z_v)$ at the projected
pixel, using nearest depth samples. Reference depth is between 5 cm and 8 m.
The gallery uses sites inside the common support interpolation window.
Relative to the nominal crop origin $(48,8)$, the support and query
windows are $[2h,224-2h)^2$ and $[h,224-h)^2$, respectively.
All gallery IDs are search candidates in both queries. A site enters the
retrieval denominator if its ground-truth projection lies inside both
unshifted query interpolation windows. This is a geometric window check
with no separate query depth or occlusion test. The geometry, candidate IDs,
and evaluation masks are shared across arms within a checkpoint.
Appendix~\ref{app:coverage} lists the exclusions.

\begin{figure}[!htbp]
 \centering
 \includegraphics[width=0.88\linewidth]{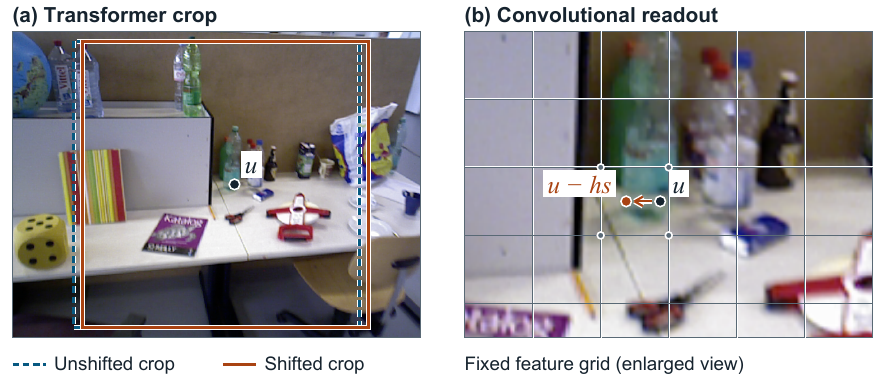}
 \caption{Effect of a horizontal support offset.
 (a) The transformer shifts the crop origin right by $h=7$ px in this
 stride-14 example. The projected image location $u$ is fixed.
 (b) On the fixed stride-16 convolutional grid, the bilinear readout moves
 left from $u$ to $u-hs$ ($h=8$ px and $s=(1,0)$).
 Both panels illustrate the geometry on the same TUM RGB-D
 frame~\cite{tum2012}, \href{https://cvg.cit.tum.de/data/datasets/rgbd-dataset/download}{\texttt{fr3/long\_office\_household}},
 timestamp 1341848054.286801. The frame is color-adjusted and annotated,
 with a detail crop in (b). Image license:
 \href{https://creativecommons.org/licenses/by/4.0/}{CC BY 4.0}.}
 \label{fig:support-offset}
\end{figure}

\paragraph{Feature sampling and cost.}
For transformers the support offset moves the origin of a $224\times224$
crop by either 0 or $h$ along each axis. Interpolation uses the corresponding
site coordinates in each crop, preserving the projected location in the
common interior. The crop boundaries and their image context change
(Figure~\ref{fig:support-offset}).
For ResNet-50 and ConvNeXtV2-B~\cite{resnet2016,woo2023convnextv2}
the encoder uses a full-frame stride-16 map and bilinearly resamples it
at $u_v-hs$. Except at zero offset, the support readout is displaced
from the ground-truth projection on the fixed map. The archived constructor makes four
duplicate full-frame forwards per convolutional support and the sampler
uses the first map for every offset. Reusing it requires one encoder
forward per support and four readouts for the mean. Transformers require
four distinct support forwards to form the mean. Both galleries use one
unshifted forward per query and store one descriptor per site.
Schedule search is an additional map-build operation for \arm{MinSched}.

\paragraph{Retrieval rules.}
With query tensor $Q\in\mathbb R^{2\times N\times D}$, the archived
schedule scorer uses the channel norm over \emph{all map sites}.
For each endpoint $q$ and channel $d$ its query term is
\[
 Q'_{qid} = \frac{Q_{qid}}{\max\!\left((\sum_{i'=1}^{N}Q_{qi'd}^{2})^{1/2},10^{-12}\right)} .
\]
The scorer uses this norm before selecting eligible rows. The replay crosses this site-axis
rule with standard per-descriptor feature-axis normalization over $d$.
Both rules normalize each gallery descriptor over features with the same
floor, multiply query and gallery vectors, and take the first maximizing
candidate ID. Feature-axis normalization is a scalar rescaling of each
query vector. Site-axis normalization can change its direction through
channel reweighting. The shipped \arm{PhaseAvg} scores used the feature-axis
rule. A shipped schedule-versus-mean comparison therefore changes both the
scorer and the gallery.

\section{Controlled schedules and matched scoring}
\label{sec:results}

\paragraph{Evidence chronology and inference.}
Wave 1 rebuilt the pipeline for a protocol frozen on 30 November
2026~\cite{wave1protocol}.
Of 66 proposed packets across 11 TUM recordings, 57 pass eligibility at
all four checkpoints: DeiT-Ti/16, DINOv2-S/14, FiT3D-S/14 and
ResNet-50~\cite{touvron2021,oquab2024,fit3d2024,resnet2016}.
The protocol specified cosine and repeated identical zero-offset
\arm{Common} draws. The runner used site-axis scoring for schedule
retrieval and four global XOR shifts for \arm{Common}. The 1 December
expansion was informed by wave 1. The matched rescoring and schedule
reconstruction are post-study audits of existing recordings. Round 1
replayed cached common-family galleries and rescored saved poses. Round 2
reconstructed the extremal schedule banks. Their six-slot pilots checked
implementation parity. We report the 95\% reanalysis of the round-1
endpoints (whose original audit used 90\% intervals) and the 95\%
intervals from round 2. Appendix~\ref{app:protocol} describes the archival
packet-level tests.

We average sites or endpoints within packet, then packets within
recording, and give recordings equal weight. Intervals are marginal
percentiles of 10,000 paired recording resamples. The secondary analyses
use six fr3 recordings, the range over all 11 single-recording deletions,
and 5 and 10 cm tolerances. Overlapping windows and checkpoints on the
same packets retain their recording as the inference unit.

\paragraph{Reconstructing the extremal banks.}
For ResNet-50 and DINOv2-S/14 we extract support features and rebuild all
four draws of both schedules in archived assignment order. The six-slot
pilot uses packet 0 from floor, walking static, and walking xyz for each
checkpoint and checks parity before computing cosine outcomes. An initial
DINOv2 assignment mismatch was a global XOR, which permutes the four
draws. The amended check compares relative bits and tests both coherence
scores within $10^{-9}$ of the archived extremum. The re-extracted-query
attempt passed the pilot but five DINOv2 production slots missed the
prospective query-cosine threshold (minimum first percentile
0.9999207). Before inspecting any cosine aggregate, the audit fixed both
scorers to the original float16 queries promoted to float64 and repeated
the pilot.

All 114 final checkpoint--packet slots pass identical mask and site
alignment checks, position and weight tolerances ($2\times10^{-6}$ m
and $2\times10^{-6}$, respectively), and the coherence check. The
first-percentile row cosine with the available base ($r=0$) gallery
exceeds 0.99999 in both schedules for both checkpoints. Minimum
per-slot, per-schedule eligible winner agreement across all four draws
and both queries under site-axis scoring is 99.54\% for DINOv2-S/14 and
99.04\% for ResNet-50, above the 99\% threshold. The production scoring
checks the ordered-pair reference against winner frequencies and tests
singleton equality. Original weight bytes remain unverified.
Appendix~\ref{app:protocol} and the companion document the audit.

\begin{figure}[!htbp]
 \centering
 \includegraphics[width=\linewidth]{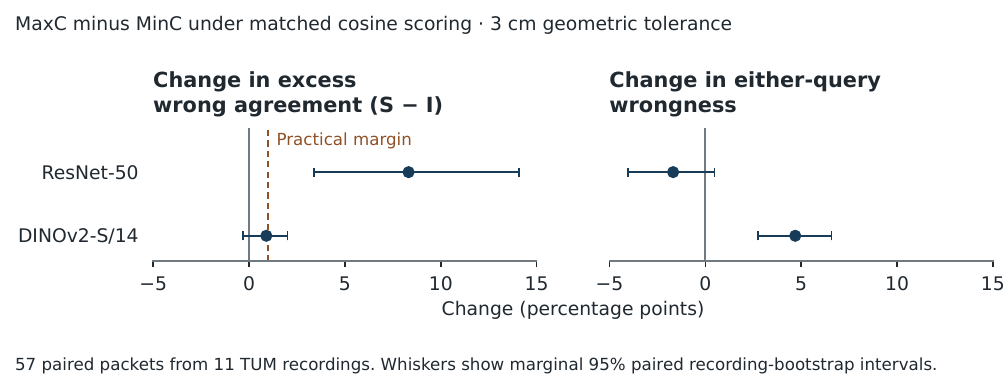}
 \caption{High-minus-low coherence contrasts under matched cosine at
 3 cm. Points are equal-recording means and whiskers are marginal 95\%
 paired recording-bootstrap intervals. The 1 pp practical margin applies
 to excess wrong agreement.}
 \label{fig:matched-cosine}
\end{figure}

\paragraph{Primary matched-cosine contrast.}
For ResNet-50, the high-coherence schedule raises $S-I$ by $+8.32\pp$
[3.38, 14.07], with shared risk up $+6.61\pp$ and the independent
reference down $-1.71\pp$ (Table~\ref{tab:evidence} and
Figure~\ref{fig:matched-cosine}). The full interval
exceeds the 1 pp practical margin, carried forward from the frozen
wave-1 excess-agreement convention~\cite[\S\S4--5]{wave1protocol}.
The change in either-query wrongness
is $-1.68\pp$ [$-4.05$, 0.47], leaving that error change unresolved.
For DINOv2-S/14, excess changes by $+0.90\pp$ [$-0.30$, 2.01].
That interval spans zero and the 1 pp margin, leaving the direction and
practical size unresolved. Either-query wrongness rises by $+4.69\pp$
[2.74, 6.58].

The absolute 3 cm either-query rates under cosine are high under both
schedules. From \arm{MinC} to \arm{MaxC} they go from 76.88\% to 75.20\%
for ResNet-50 and from 68.85\% to 73.54\% for DINOv2-S/14. A single
out-of-tolerance retrieval at either endpoint suffices to count the
pair as wrong. The denominator includes sites whose ground-truth
projections fall inside both query windows, regardless of whether the
point is visible in both endpoint images. Since eligibility uses no
query depth or occlusion check, the effect of screening for visibility
in both views remains open.

Changing support schedules can change either query's
winner frequencies. At identical per-view offset counts, the contrast
measures the joint effect of offset co-occurrence under each implemented
sampler. The secondary 3 cm contrast between configurations
(ResNet-50 minus DINOv2-S/14) is \PairedConfigurationContrast{} after
pairing by recording. The ResNet-50 sampler displaces support readouts
on a fixed feature map. The DINOv2-S/14 sampler changes crop origin
and context while reading at the physical projection. The difference
is specific to these two checkpoint-and-sampler configurations.
The assignment changes multiple joint offsets together, so a scalar
coherence mechanism remains unresolved.

\begin{table}[!t]
\centering
\footnotesize
\setlength{\tabcolsep}{3.2pt}
\begin{tabular}{@{}llrrrr@{}}
\toprule
Scorer & Estimate & $S$ & $I$ & $S-I$ & Either query wrong \\
\midrule
\MatchedScheduleRows
\bottomrule
\end{tabular}
\caption{Primary 3 cm schedule audit on 57 paired packets from 11 TUM
recordings per checkpoint. Levels show \arm{MinC} $\to$ \arm{MaxC} in
percent. Differences are high minus low in pp with marginal 95\%
paired recording-bootstrap intervals. Cosine and site axis use the same
reconstructed galleries and archived queries. Archived rows use the
original site-axis winner lists. Either query wrong is a shared-draw risk.}
\label{tab:evidence}
\end{table}

\paragraph{Scorer comparison and sensitivity.}
Reconstructed site-axis excess rises by $+6.47\pp$ [2.10, 11.66] on
ResNet-50 and $+1.31\pp$ [0.48, 2.12] on DINOv2-S/14. Pairing the
recording-level excess contrasts gives cosine-minus-site differences of
$+1.85\pp$ [0.40, 3.37] and $-0.41\pp$ [$-0.86$, $-0.02$],
respectively. Archived winners yield similar site-axis excess contrasts.
In the four-checkpoint archived analysis, ResNet-50's $+6.47\pp$
[2.10, 11.68] combines $+2.29\pp$ in shared risk and $-4.18\pp$ in
the independent reference (Table~\ref{tab:archived}).

On fr3 alone, the two 3 cm cosine excess contrasts are $+13.45\pp$
and $+2.08\pp$ for ResNet-50 and DINOv2-S/14, respectively.
Starting from all 11 recordings, the leave-one-recording-out ranges
are [6.52, 9.40] and [0.56, 1.35] pp, respectively. At
10 cm, the secondary cosine contrast for DINOv2-S/14 is small
($+0.54\pp$ [0.09, 1.06]), and ResNet-50's either-query wrongness
decreases by $-1.80\pp$ [$-3.64$, $-0.27$]. The companion gives all
four endpoints, including their arm levels and recording sensitivities
at 3, 5, and 10 cm. The matched comparisons apply to the two checkpoints
and these TUM recordings.

\section{Common-family pairing and the choice of baseline}
\label{sec:common}

\begin{table}[t]
\centering
\footnotesize
\begin{tabular}{@{}llrrr@{}}
\toprule
Checkpoint & Scorer & $I$ (\%) & $S$ (\%) & $S-I$ (pp) \\
\midrule
\PairingRows
\bottomrule
\end{tabular}
\caption{Re-pairing queries within the common four-offset family at
3 cm. Every row uses the same 57 packets from 11 TUM recordings. The
top block reaggregates wave-1 winner lists. The bottom block is
the paired post-study replay on two expansion checkpoints. The
95\% intervals resample recordings.}
\label{tab:pairing}
\end{table}

\paragraph{Changing gallery pairing within the common family.}
The post-study audit uses cached float16 queries promoted to float64
with saved float32 galleries. The pilot verified the raw mean, singleton
$S=I$, and the covariance sum against all 16 ordered draw pairs.
Full-sample agreement with shipped site-axis common winners is 99.995\%
in each checkpoint. Agreement with shipped cosine mean winners is
99.992\% for DINOv2-B/14 and 99.842\% for ConvNeXtV2-B.
Stored precision can move near ties. On this bank, sharing a draw
under cosine raises persistent wrong agreement from 5.05\% to 7.18\%
for DINOv2-B/14 and from 10.99\% to 21.92\% for ConvNeXtV2-B
(Table~\ref{tab:pairing}). The effect is positive for both checkpoints
under either scorer, and its magnitude for ConvNeXtV2-B falls from
28.14 pp under the site-axis rule to 10.93 pp under cosine.

\begin{table}[t]
\centering
\footnotesize
\setlength{\tabcolsep}{3.8pt}
\begin{tabular}{@{}lllrrrrrr@{}}
\toprule
& & & \multicolumn{4}{c}{Fixed offset} & Uniform & Mean \\
\cmidrule(lr){4-7}
Checkpoint & Scorer & Endpoint & $(0,0)$ & $(h,0)$ & $(0,h)$ & $(h,h)$ & offset & gallery \\
\midrule
\OffsetRows
\bottomrule
\end{tabular}
\caption{Absolute risks (\%) at 3 cm with unshifted queries. Uniform
offset is the expectation over draws of a single shared offset,
equivalently the average of the four fixed-offset columns. Mean
gallery uses one raw-mean descriptor per point and one retrieval per
query. Scoring is matched within each row. Each row uses two queries
at each eligible site in 57 packets from 11 TUM recordings (12,491
paired sites for DINOv2-B/14 and 12,056 for ConvNeXtV2-B before
recording weighting).}
\label{tab:offsets}
\end{table}

\begin{figure}[t]
 \centering
 \includegraphics[width=\linewidth]{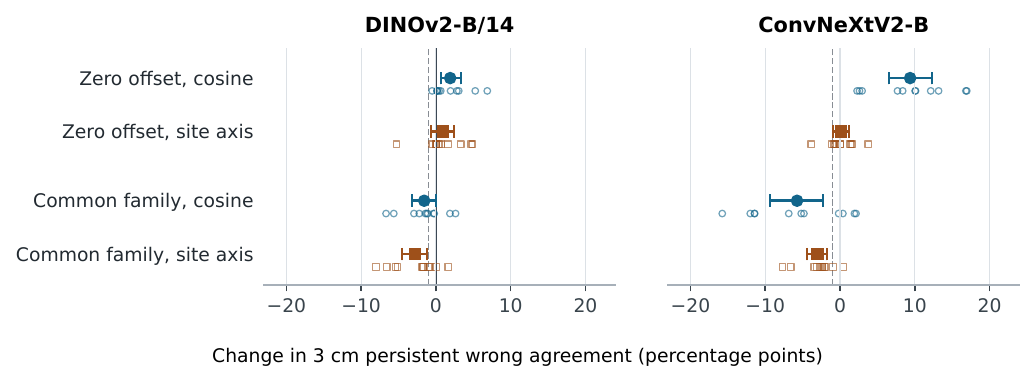}
 \caption{Mean gallery minus each baseline under a matched scorer.
 Open markers show individual recordings. Filled marks give
 equal-recording means and 95\% paired recording-bootstrap intervals.
 The dashed line marks a 1 pp practical reduction. The common-family
 baseline is the shared-draw risk averaged across four offset galleries.}
 \label{fig:scoring}
\end{figure}

\paragraph{The gallery baseline changes the conclusion.}
With unshifted queries, zero offset has the lowest 3 cm risk among the
four individual offsets on both checkpoints, for both persistent and
either-query wrongness under cosine (Table~\ref{tab:offsets}). Relative
to zero offset, the mean gallery raises persistent error on both
checkpoints. The DINOv2-B/14 increase is $+1.91\pp$ [0.67, 3.35].
The LOO ranges are [1.42, 2.16] and [8.62, 10.09] pp and the fr3-only
changes are $+1.21$ and $+12.92$ pp. At 10 cm the DINOv2-B/14 interval
includes zero and the ConvNeXtV2-B increase remains $+5.19\pp$.
Either-query wrongness rises by $+16.52\pp$ [9.12, 24.43] for
ConvNeXtV2-B. The DINOv2-B/14 estimate is $+1.94\pp$ [$-0.64$, 4.47].
For ConvNeXtV2-B, the positive offset indices shift support readouts
in one direction per axis. Equal offset counts in the raw mean still
mix displaced support readouts with the aligned zero-offset readout.
This can reduce spatial alignment with the unshifted query. The
zero-offset comparison therefore leaves phase matching unresolved.

Relative to the uniform-offset risk, the mean gallery reduces 3 cm
persistent error on both checkpoints, by 1.56 pp on DINOv2-B/14.
The reduction interval clears the 1 pp practical margin for
ConvNeXtV2-B and spans it for DINOv2-B/14 (Fig.~\ref{fig:scoring}).
ConvNeXtV2-B's either-query change against this baseline is
$+1.10\pp$ [$-0.17$, 2.32]. Thus a reduction in shared wrong agreement
can occur alongside a higher point estimate of absolute wrongness.
Under matched site-axis scoring, the 3 cm persistent-error changes
against zero offset are $+0.92\pp$ [$-0.69$, 2.43] and $+0.13\pp$
[$-0.99$, 1.24]. The shipped mixed-scorer ConvNeXtV2-B contrast goes
from the site-axis zero-offset gallery (42.89\%) to the shipped cosine
mean gallery (16.18\%). Under matched cosine, the replay mean
(16.17\%) raises risk by $+9.38\pp$ [6.49, 12.29] relative to zero
offset. The mean minus uniform-offset contrast is $-5.75\pp$
[$-9.32$, $-2.22$].
Table~\ref{tab:sensitivity}
reports both endpoints at 3, 5 and 10 cm.

\section{Conditional geometric evaluation}
\label{sec:pose}

The pose harness uses query pixel sites projected with the ground-truth
query pose. For each eligible query, rank matches by the top-two score
margin under the arm's scorer and take up to 64. A ground-truth
front-facing guard drops retrieved candidates with depth at most 5 cm
without refilling the budget. Ranking and candidate filtering are
arm-dependent even though the input query sites are shared.
Precision measures reprojection error
at most 5 pixels among the surviving correspondences (zero for an empty
set). Pose uses the retrieved world points and their query pixels in
EPnP-RANSAC~\cite{epnp2009,ransac1981}, with 100 iterations, 3 px inlier
tolerance, confidence 0.99, at least six inliers, and iterative inlier
refinement. The replay resets the OpenCV seed per attempt.

OpenCV returns the world-to-camera transform $T_{cw}=(R_{cw},t_{cw})$.
Ground truth is $T_{wc}^{\rm gt}$. We compute translation error from
$-R_{cw}^{\mathsf T}t_{cw}$ and $t_{wc}^{\rm gt}$ in world coordinates,
and angle error from $R_{cw}R_{wc}^{\rm gt}$. The replay checks invariance
to a translated world origin. Success requires at most 5 cm and 5 degrees
and includes failed fits in the denominator. This measures geometric
quality conditional on oracle-projected query sites and pose-informed
filtering.

\paragraph{Both packet endpoints.}
Across 114 endpoint attempts per replay checkpoint, ConvNeXtV2-B has
79 zero-offset successes and 47 mean-gallery successes (97 and 93 solved).
The recording-weighted difference is $-25.38\pp$ [$-34.92$,$-16.14$]
under cosine. Precision drops from 54.59\% to 26.03\%, or $-28.56\pp$
[$-36.28$,$-20.54$]. The fr3-only success change is $-34.72\pp$.
DINOv2-B/14 yields 89 and 95 successes (103 and 104 solved), for a
recording-weighted $+5.61\pp$ [0.00, 11.67] with zero change on fr3.
Its precision change is $+0.30\pp$ [$-2.44$, 2.94]. Per-recording rows
are in Table~\ref{tab:coverage}.

\paragraph{Sequential queries.}
An archived same-cosine study evaluates the first endpoint of overlapping
seven-frame windows whose starts advance by at least 12 synchronized
frames, each with its own GT-posed support map. It uses the same
oracle-projected query locations, margin ranking and GT front-facing
guard. We rescore saved
transforms from the margin-ranked run, with all 253 eligible nodes per
checkpoint across six recordings. On ConvNeXtV2-B the zero-offset,
\arm{MinSched}, and mean galleries succeed on 194, 167, and 111 nodes.
On ResNet-50 the counts are 222, 208, and 172. The recording-weighted
mean-gallery differences from zero offset are $-27.00\pp$
[$-37.24$,$-14.32$] and $-16.95\pp$ [$-25.40$,$-7.50$]. The respective
fr3-only changes are $-39.26$ and $-22.46$ pp. For the three ViTs the
recording-weighted differences range from $-1.02$ to $+0.46$ pp,
with intervals containing zero.
Table~\ref{tab:sequential} provides the coverage and success counts
by arm. This comparison reports absolute pose success and coverage.

\section{Support-only smoothing and scope}

\begin{table}[t]
\centering
\footnotesize
\begin{tabular}{@{}llrrr@{}}
\toprule
Checkpoint & Endpoint & Zero offset & Blurred zero & Mean gallery \\
\midrule
\BlurRows
\bottomrule
\end{tabular}
\caption{Exploratory support-only blur under matched cosine. Persistent
wrong agreement is measured beyond 3 cm on sites eligible in both
queries, averaged over 16 packets from four TUM recordings per
checkpoint. Precision is averaged over the 32 query attempts.
Pose success uses the oracle projections and ground-truth front-facing
guard, with unsuccessful fits included in the denominator.}
\label{tab:blur}
\end{table}

\paragraph{Support-only blur.}
An exploratory follow-up on fr1 floor, fr1 plant, fr3 sitting static,
and fr3 structure texture near uses four packets per recording and
two query attempts per packet for each checkpoint. The protocol derives
one Gaussian scale per checkpoint by expressing half a stride at
224-pixel scale in the 320-pixel working image. The bandwidths are
$\sigma=10.0$ px for DINOv2-B/14 and $11.43$ px for ConvNeXtV2-B.
Only the five support RGB images change. Both endpoint descriptors
and the sampled geometry are identical across arms. The unblurred
zero-offset, blurred zero-offset and unblurred raw-mean galleries all
use cosine following a pilot scoring amendment. The earlier joint
support-and-query perturbation motivated the follow-up.

At the tested scale, blur raises 3 cm persistent wrong agreement and
lowers precision and pose success for both checkpoints
(Table~\ref{tab:blur}). The increase in persistent wrong agreement
is present in each of the four recordings for both checkpoints. In
parallel four-offset banks, $S-I$ rises from 2.35 to 6.78 pp for
DINOv2-B/14 and from 10.65 to 17.47 pp for ConvNeXtV2-B. These
descriptive comparisons provide a negative result for the tested
single-scale intervention. They leave other bandwidths and
sampling filters unresolved.

\paragraph{Scope.}
The matched interventions are conditional on eligible TUM packets,
their candidate maps, and their unshifted queries. Jointly varying
query and support phases while holding spatial alignment and context
fixed would address phase matching directly. The current experiments
leave free query sampling, other observed corpora, and architecture-level
effects open.
Appendix~\ref{app:protocol} records the expansion, corpus attrition, and
exploratory controls.

\section{Conclusion}

Independent re-pairing measures how sharing a gallery draw changes
same-wrong-point agreement while preserving each query's winner
frequencies in that bank. Under matched cosine, changing relative
support offsets increases this excess by more than 1 pp for ResNet-50
over its full 95\% interval. The DINOv2-S/14 contrast remains unresolved
at 3 cm even though either-query wrongness rises. In a separate replay,
the raw-mean gallery reduces same-wrong-point agreement against
uniform-offset risk and increases it against fixed zero offset.
ConvNeXtV2-B also loses either-query accuracy and oracle-projected pose
success against zero offset. These results support reporting the pairing
reference, the gallery baseline, and absolute geometric endpoints
together for the tested configurations.

\bibliographystyle{plain}
\bibliography{refs}

\begin{thebibliography}{10}

\bibitem{bh1995}
Yoav Benjamini and Yosef Hochberg.
\newblock Controlling the false discovery rate: A practical and powerful approach to multiple testing.
\newblock {\em Journal of the Royal Statistical Society: Series B}, 57(1):289--300, 1995.

\bibitem{ercan2026}
O{\u{g}}uzhan Ercan.
\newblock Phase marginalization for patch-grid instability in vision transformers.
\newblock {\em arXiv:2606.08132}, 2026.
\newblock \url{https://arxiv.org/html/2606.08132v1}.

\bibitem{ransac1981}
Martin~A. Fischler and Robert~C. Bolles.
\newblock Random sample consensus: A paradigm for model fitting with applications to image analysis and automated cartography.
\newblock {\em Communications of the ACM}, 24(6):381--395, 1981.

\bibitem{iclnuim2014}
Ankur Handa, Thomas Whelan, John McDonald, and Andrew~J. Davison.
\newblock A benchmark for {RGB-D} visual odometry, {3D} reconstruction and {SLAM}.
\newblock In {\em ICRA}, 2014.
\newblock \url{https://doi.org/10.1109/ICRA.2014.6907054}.

\bibitem{resnet2016}
Kaiming He, Xiangyu Zhang, Shaoqing Ren, and Jian Sun.
\newblock Deep residual learning for image recognition.
\newblock In {\em CVPR}, 2016.

\bibitem{jiang2026}
Haodong Jiang, Mingzhe Li, and Junfeng Wu.
\newblock Preserve, then resolve: Many-to-many association and robust estimation with general-purpose visual features.
\newblock {\em arXiv:2604.23670}, 2026.
\newblock \url{https://arxiv.org/abs/2604.23670v3}.

\bibitem{kuncheva2003}
Ludmila~I. Kuncheva and Christopher~J. Whitaker.
\newblock Measures of diversity in classifier ensembles and their relationship with the ensemble accuracy.
\newblock {\em Machine Learning}, 51(2):181--207, 2003.
\newblock \url{https://doi.org/10.1023/A:1022859003006}.

\bibitem{epnp2009}
V.~Lepetit, F.~Moreno-Noguer, and P.~Fua.
\newblock {EPnP}: An accurate $o(n)$ solution to the {PnP} problem.
\newblock {\em IJCV}, 2009.

\bibitem{oquab2024}
M.~Oquab et~al.
\newblock {DINOv2}: Learning robust visual features without supervision.
\newblock {\em TMLR}, 2024.

\bibitem{bonn2019}
Emanuele Palazzolo, Jens Behley, Philipp Lottes, Philippe Giguere, and Cyrill Stachniss.
\newblock {ReFusion}: {3D} reconstruction in dynamic environments for {RGB-D} cameras exploiting residuals.
\newblock In {\em IROS}, 2019.
\newblock \url{https://www.ipb.uni-bonn.de/data/rgbd-dynamic-dataset/}.

\bibitem{openscene2023}
Songyou Peng, Kyle Genova, Chiyu Jiang, Andrea Tagliasacchi, Marc Pollefeys, and Thomas Funkhouser.
\newblock {OpenScene}: {3D} scene understanding with open vocabularies.
\newblock In {\em CVPR}, 2023.
\newblock arXiv:2211.15654.

\bibitem{tum2012}
J.~Sturm et~al.
\newblock A benchmark for the evaluation of {RGB-D SLAM} systems.
\newblock In {\em IROS}, 2012.

\bibitem{tumformat}
{Technical University of Munich, Computer Vision Group}.
\newblock {TUM RGB-D} benchmark file formats and camera calibration.
\newblock \url{https://cvg.cit.tum.de/data/datasets/rgbd-dataset/file_formats}.

\bibitem{touvron2021}
H.~Touvron et~al.
\newblock Training data-efficient image transformers \& distillation through attention.
\newblock In {\em ICML}, 2021.

\bibitem{nff3dv}
Vadim Tschernezki, Iro Laina, Diane Larlus, and Andrea Vedaldi.
\newblock Neural feature fusion fields: {3D} distillation of self-supervised {2D} image representations.
\newblock In {\em 3DV}, 2022.

\bibitem{wave1protocol}
Wave-1 confirmatory protocol, 2026.
\newblock Frozen 30 November 2026. Archived in the anonymous companion, \texttt{protocol-confirmatory.md}.

\bibitem{woo2023convnextv2}
Sanghyun Woo, Shoubhik Debnath, Ronghang Hu, Xinlei Chen, Zhuang Liu, In~So Kweon, and Saining Xie.
\newblock {ConvNeXt V2}: Co-designing and scaling {ConvNets} with masked autoencoders.
\newblock In {\em CVPR}, pages 16133--16142, 2023.
\newblock \url{https://doi.org/10.1109/CVPR52729.2023.01548}.

\bibitem{fit3d2024}
Yuanwen Yue, Anurag Das, Francis Engelmann, Siyu Tang, and Jan~Eric Lenssen.
\newblock Improving {2D} feature representations by {3D}-aware fine-tuning.
\newblock In {\em ECCV}, 2024.

\bibitem{zhang2019}
Richard Zhang.
\newblock Making convolutional networks shift-invariant again.
\newblock In {\em ICML}, 2019.

\end{thebibliography}

\appendix
\section{Protocol-to-estimand record}
\label{app:protocol}

\paragraph{Recording selection and execution.}
The original five calibration recordings were fr1 desk, fr1 desk2,
fr1 room, fr2 xyz, and fr3 long office household. Wave 1 uses a
disjoint rebuilt sample (Table~\ref{tab:coverage}). Unavailable
fr1 walking and sitting sequences were replaced with fr3 motion
sequences before scoring. The map consistency and eligibility
filters exclude nine proposed packets in the final wave-1 sample.
Six new TUM recordings in the expansion are fr1 xyz, fr2 desk,
fr2 desk with person, fr3 no structure texture far, fr3 structure
texture far, and fr3 sitting rpy. These reflect pre-scoring
substitutions for unavailable archives. The second-corpus plan moved
from 7-Scenes to Bonn and, after the Bonn ingest failure, to rendered
ICL-NUIM. The archived sequential estimates use the margin-ranked run
after a pilot ranking correction.

\paragraph{Archival wave-1 tests.}
H1 reports the fraction of packets above coherence 0.25 and its
median. The fraction is $16/57$ or $18/57$ depending on stride, and
medians lie from 0.043 to 0.081. This describes the observed packets.
H2 is the one-sided zero-null permutation on paired packet
\arm{MaxC}$-$\arm{MinC} excess. H3 archives the median and mean
common-family excess with a bootstrap interval for the mean.
Its as-run packet-pooled medians (table order) are 1.22, 1.53, 1.84,
and 21.52 pp. H4 selects the 19 packets in the top attainable-contrast
tercile for each checkpoint. The means for common-family risk minus
eight-draw \arm{Diverse} risk are 0.75, 1.76, 1.20 and 10.32 pp.
Its one-sided packet permutation tests zero as the null, whereas
the frozen 3 pp threshold specifies materiality in the risk
difference. The \arm{Diverse} arm used eight independently drawn
assignments reused across packets in each recording and checkpoint.
Its per-view offset frequencies can be unbalanced.
H5 proposed the $\pm1\pp$ convolutional null. The
recording-bootstrap interval for ResNet-50 is $[2.10,11.68]$ pp at
3 cm. H6 is an as-run packet-level Spearman permutation of
common-family $S-I$ versus the zero-offset assignment's delivered
$C$, with $\rho=0.45$--$0.54$. It measures an across-packet
association. The archived Benjamini--Hochberg family~\cite{bh1995}
has 12 tests, checkpoint $\times\{\mathrm{H2,H4,H6}\}$, at $q=0.10$.
The minimum-attainable raw $p$ for H2 is $1/10001$ for each
checkpoint, with adjusted $q\approx0.00024$. Draws and errors
cluster within recordings, so the main claims use recording-weighted
contrasts.

\paragraph{Registered predictor addendum.}
The addendum compared total descriptor dispersion $V_1$ with
dispersion projected along a single rival-dependent direction $V_2$.
The archived 3 cm \texttt{analysis\_theory.json} reports mean packet
AUCs $(V_1,V_2)$ of $(0.586,0.555)$ for DeiT-Ti/16, $(0.642,0.604)$
for DINOv2-S/14, $(0.557,0.531)$ for FiT3D-S/14, and $(0.489,0.618)$
for ResNet-50 (49, 52, 52, and 48 packets with measurable AUCs).
The three transformer comparisons miss the registered direction for B1.
The archive pools packet AUCs and runs a one-sided paired permutation.
It does not implement the specified recording split for this comparison.
For B2, the script uses separate between-packet Spearman tests of
wrong rate against coherence and against packet $V_2$ AUC. Coherence
has the larger signed correlation in all four checkpoints. Those tests
do not implement the planned paired ranking comparison. B3 proposed
an observational projected-dispersion bound, and the archived
predictor analysis does not report that check. In a later predictor
screen, the implemented margin signal-to-noise score omitted the
proposed Walsh covariance term. The companion includes the freeze,
deviations, archived predictor output, and split membership.

\paragraph{Expansion and corpus coverage.}
Seven additional checkpoints use the same 57 TUM packets. The expansion
also includes 36 packets from six new observed TUM recordings and 46
packets from eight rendered ICL-NUIM sequences, each with 11
checkpoints~\cite{iclnuim2014}. For DINOv2-B/14, the recording-weighted
3 cm site-axis excess contrasts are $+1.11$ [0.02, 2.22], $+1.36$
[0.63, 2.03], and $+1.88$ [1.01, 2.74] pp on the original TUM
packets, new TUM recordings, and rendered sequences, respectively.
For ConvNeXtV2-B the corresponding contrasts are $+10.28$ [5.25, 15.65],
$+10.18$ [4.20, 16.78], and $+10.62$ [7.59, 13.43] pp.
These are descriptive reaggregations. The archived packet-level
expansion applied BH across 29 checkpoint-by-corpus tests.

Bonn RGB-D Dynamic is an ingest attrition check~\cite{bonn2019}.
On five recordings, the initial long-gap probe had two failed 20 ms
GT associations, two comparisons with no surviving correspondences,
and a 19.9 cm median depth residual at gap 200 on the remaining
recording. The regenerated gap-one sweep gave median residuals of
2.5--9.3 cm over 21--37 frame pairs per recording. An early DeiT probe
scored six packets on two recordings. A later 30-packet probe retained
seven maps, with 9--120 sites per map and 0.3--8.8 mm/frame motion.
Bonn packets contribute no observations to the reported contrasts.
Exploratory alternate banks and content shifts changed the offset
distribution or scoring, and the ICP screen changed the support
depth tolerance and retained map.

\section{Coverage and replay sensitivity}
\label{app:coverage}

\begin{table}[ht!]
\centering
\footnotesize
\setlength{\tabcolsep}{3.3pt}
\begin{tabular}{@{}lrrrrrrrrr@{}}
\toprule
& \multicolumn{4}{c}{\arm{MinC}} & \multicolumn{4}{c}{\arm{MaxC}} & High minus low \\
\cmidrule(lr){2-5}\cmidrule(lr){6-9}\cmidrule(l){10-10}
Checkpoint & $S$ & $I$ & $S-I$ & Either & $S$ & $I$ & $S-I$ & Either & $\Delta(S-I)$ \\
\midrule
\ScheduleRows
\bottomrule
\end{tabular}
\caption{Four-checkpoint archived site-axis schedule analysis at 3 cm.
Levels are percentages. Contrasts are in pp with marginal 95\% paired
recording-bootstrap intervals. Each checkpoint uses the same 57
packets from 11 TUM recordings.}
\label{tab:archived}
\end{table}

\begin{table}[ht!]
\centering
\scriptsize
\setlength{\tabcolsep}{4pt}
\begin{tabular}{@{}lrrrrrr@{}}
\toprule
Checkpoint & cm & $\Delta(S-I)$ [95\% CI] & fr3 & LOO range & $\Delta S$ & $\Delta I$ \\
\midrule
\ScheduleSensitivityRows
\bottomrule
\end{tabular}
\caption{High minus low support-schedule differences under the archived
site-axis rule in pp, with the paired recording-bootstrap interval,
six-recording fr3 subset, and leave-one-recording-out range for the
excess. The full study uses 57 packets across 11 recordings.
The companion JSON provides all per-recording estimates and the
uncertainty of the component contrasts.}
\label{tab:schedule-sensitivity}
\end{table}

\begin{table}[ht!]
\centering
\scriptsize
\setlength{\tabcolsep}{3.5pt}
\begin{tabular}{@{}lrr rrrr rrrr@{}}
\toprule
 & & & \multicolumn{4}{c}{DINOv2-B/14} & \multicolumn{4}{c}{ConvNeXtV2-B} \\
\cmidrule(lr){4-7}\cmidrule(l){8-11}
 & & & \multicolumn{2}{c}{Zero} & \multicolumn{2}{c}{Mean} & \multicolumn{2}{c}{Zero} & \multicolumn{2}{c}{Mean} \\
Recording & Kept & Excluded IDs & Prec. & Succ./fit & Prec. & Succ./fit & Prec. & Succ./fit & Prec. & Succ./fit \\
\midrule
\FixedBudgetRecordingRows
\bottomrule
\end{tabular}
\caption{Wave-1 and replay coverage. Six packet IDs were proposed per
recording, numbered 0--5. Exclusions are packets with an empty map or
no eligible query sites under the archived geometry. Fixed-budget columns
report mean endpoint precision (percent) and successful/solved counts
under cosine. There are $2\times$ kept packets attempted per arm and
checkpoint within each recording.}
\label{tab:coverage}
\end{table}

\begin{table}[ht!]
\centering
\scriptsize
\setlength{\tabcolsep}{2.9pt}
\begin{tabular}{@{}lrlllll@{}}
\toprule
Recording & Nodes & DeiT-Ti & DINOv2-S & FiT3D-S & ResNet-50 & ConvNeXtV2-B \\
\midrule
\SequentialRecordingRows
\bottomrule
\end{tabular}
\caption{Sequential pose outcomes by recording in the margin-ranked
archive after camera-center correction. Each entry has counts in the
order zero offset / MinSched / mean gallery. The colon separates
successful and solved counts. All eligible nodes are attempted in every
arm and form the denominator.}
\label{tab:sequential}
\end{table}

\begin{table}[ht!]
\centering
\scriptsize
\setlength{\tabcolsep}{2.5pt}
\begin{tabular}{@{}llrrrrr@{}}
\toprule
 & & & \multicolumn{2}{c}{Persistent wrong} & \multicolumn{2}{c}{Either-query wrong} \\
\cmidrule(lr){4-5}\cmidrule(l){6-7}
Checkpoint & Scorer & cm & vs. zero & vs. family & vs. zero & vs. family \\
\midrule
\RetrievalSensitivityRows
\bottomrule
\end{tabular}
\caption{Mean gallery minus baseline at 3, 5 and 10 cm, in percentage
points with 95\% recording-bootstrap intervals. The 11 recordings
contribute equally. The replay files give per-offset levels, $S$, $I$,
recording-specific contrasts, and sensitivity columns.}
\label{tab:sensitivity}
\end{table}

\section{Reproducibility}

The \texttt{reproducibility.md} companion
provides commands, schemas, checksums, and a claim-to-artifact map.
The round-1 replay starts from cached descriptors and saved transforms
and requires no encoder forward. The round-2 audit reconstructs support
galleries from RGB-D packets and uses the same original queries for both
scorers. Its roster contains the exact packet, frame, and pose membership.
The bundle includes the pilot, production records, per-recording
estimates, protocol amendments, source hashes, and reconstruction
environment and checkpoint identifiers. The acquired checkpoint
revisions identify the reconstruction inputs. Exact original weight
digests remain unavailable, so geometry and archived-gallery and
winner parity provide the empirical replication controls.
\end{document}